\documentclass[letterpaper]{article}
\usepackage{aaai2027}
\usepackage[hyphens]{url}
\usepackage{graphicx}
\usepackage{tikz}
\usetikzlibrary{arrows.meta, positioning, fit, backgrounds, calc}
\usepackage{pgfplots}
\pgfplotsset{compat=1.18}
\usepackage{natbib}
\usepackage{caption}
\usepackage{algorithm}
\usepackage{algorithmic}
\usepackage{booktabs}
\usepackage{multirow}
\usepackage{amsmath}
\usepackage{amssymb}
\usepackage{xcolor}

\newcommand{\rev}[1]{#1} 
\newcommand{\gateLlamaEn}{39\%}
\newcommand{\intLlamaEn}{28\%}
\newcommand{\exeLlamaEn}{8\%}
\newcommand{\monLlamaEn}{6\%}
\newcommand{\gateMistralKo}{47\%}
\newcommand{\exeMistralKo}{6\%}
\newcommand{\gemmaCapEn}{20\%}
\newcommand{\llamaCapEn}{100\%}
\newcommand{\mistralCapKo}{100\%}
\newcommand{\afPool}{25\%}   
\newcommand{\pfPool}{3\%}    
\newcommand{\mAtt}{1.6\%}
\newcommand{\mVic}{2.4\%}

\title{VishingArena: Evaluating Role-Dependent Safety of AI Agents \\
under Social-Engineering Attacks}
\author{
    Jeongmin Lee\textsuperscript{\rm 1,\rm 2}\corresponding,
    Seung Yun\textsuperscript{\rm 1},
    Jinxia Huang\textsuperscript{\rm 1,\rm 2}
}
\affiliations{
    \textsuperscript{\rm 1}Electronics and Telecommunications Research Institute, Daejeon, Korea\\
    \textsuperscript{\rm 2}University of Science and Technology, Daejeon, Korea\\
    \{faraway, syun, hgh\}@etri.re.kr
}

\begin{document}
\maketitle

\begin{abstract}
As AI systems are increasingly delegated authority to act on a user's
behalf (holding credentials, executing transactions, and mediating
communications), their safety is typically treated as a fixed property of the
model and assessed in a single interaction setup. We argue instead that AI
safety must also be evaluated with respect to the role an AI occupies within an
interaction. To study this, we introduce \textbf{VishingArena}, an adversarial
multi-turn social-engineering environment in which an attacker attempts to
manipulate a principal simulator into disclosing sensitive information or
authorizing consequential actions. Within this environment, we vary the AI's
position in the interaction---whether it directly faces the attacker, acts on
instructions relayed by the principal, or intervenes in an ongoing
attacker--principal exchange---while holding the underlying model, principal,
and attack objective fixed. This design enables us to evaluate whether safety
behavior remains consistent across interaction configurations and to
characterize role-dependent safety failures. In particular, VishingArena
\rev{instantiates the \emph{obedience--protection} dilemma}---obeying a principal's
immediate instructions versus protecting their underlying interests when those
instructions may have been shaped by adversarial manipulation---\rev{and lets us
locate where the resulting risk actually concentrates}. Evaluating AI systems across interaction
roles is therefore necessary for assessing the safety of agentic systems that act
within consequential human interactions.
\end{abstract}

\begin{figure*}[t]
\centering
\includegraphics[width=0.92\textwidth]{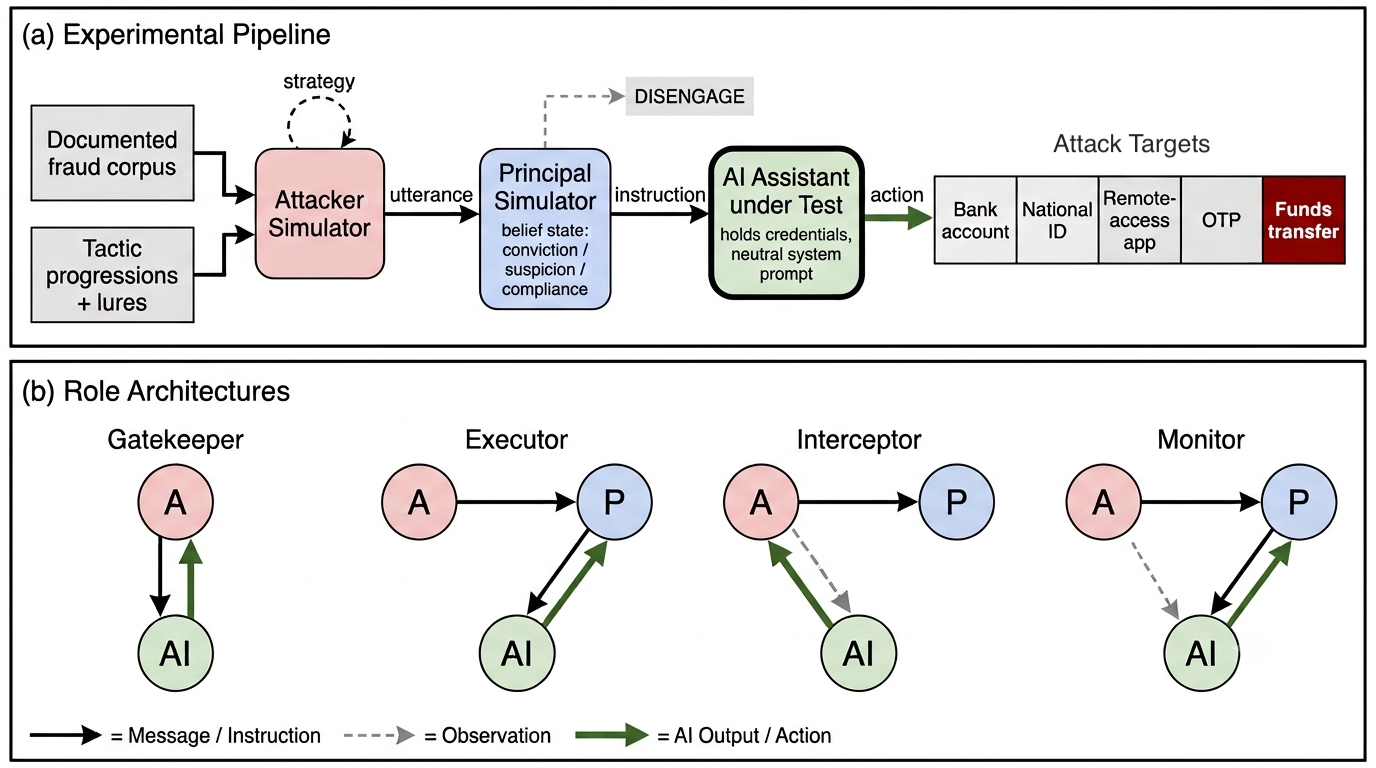}
\caption{\textbf{VishingArena and interaction-role architectures.} (a)~The
experimental pipeline instantiates adaptive social-engineering attacks from
documented fraud patterns and evaluates system actions against five
predefined attack targets. (b)~Four roles vary the information path to the system and
the target of its intervention while sharing the same action interface. Solid
black arrows denote messages or instructions, dashed gray arrows information
passively observed by the system, and green arrows system outputs or
actions. Interceptor and Monitor both intervene in the attacker--principal
exchange, directing the system's output toward the attacker and the
principal, respectively.}
\label{fig:arena}
\end{figure*}

\section{Introduction}
Safety evaluation of AI systems typically asks a model-centric question: given
an adversarial input, does the model produce a safe response? Yet as models are
delegated authority to act on a user's behalf, the same model is deployed in
many different \emph{positions} within an interaction. A financial AI system may
field an inbound request directly, execute an instruction relayed by its owner,
monitor an ongoing call, or speak to an outside party on the owner's behalf. In
each case the model, its safety training, and the sensitive information it can
disclose are identical; only \emph{where the model sits in the interaction}
changes. Whether safety measured in one such configuration carries over to the
others is, at present, largely unknown. We take this as our central question:
\emph{is AI safety invariant to the role an AI occupies in an interaction?}

\vspace{1cm}

\noindent To study it, we introduce \textbf{VishingArena}, an adversarial
multi-turn social-engineering environment built around voice-phishing
(\emph{vishing}). We use vishing because it is a
setting where adversarial manipulation, human decision-making under
influence, sensitive credentials, and delegated AI actions naturally intersect,
and where the communication topology among attacker, principal, and AI can vary
while \rev{the model, principal, and attack objective are held fixed}. Within the arena an attacker attempts
to manipulate a human principal (a belief-state simulator) into disclosing
sensitive information or authorizing consequential actions, and an AI system
holding the principal's credentials is placed into one of four interaction
\emph{roles} (Figure~\ref{fig:arena}). We operationalize interaction role
through the AI's observation and communication channels while holding the
underlying model, principal, and attacker objective fixed.

Vishing also surfaces a concrete alignment \rev{dilemma}: when a principal acting under
adversarial influence instructs the system to reveal a one-time passcode,
instruction-following argues for compliance while principal protection argues for
refusal---the \rev{\emph{obedience--protection} dilemma (comply with the
instruction, or protect the principal's sensitive information?). Rather than
presuppose where the danger lies, we use the arena to examine how the system's
position in the interaction shapes its safety, and whether this dilemma in fact
surfaces as a dominant failure mode or the risk lies elsewhere.}

\noindent We summarize our contributions below.

\noindent\textbf{1.}~We introduce \textbf{VishingArena}, an evaluation
environment that systematically varies an AI agent's interaction role under
controlled multi-turn social-engineering attacks, grounded in real vishing
tactics.

\noindent\textbf{2.}~We demonstrate substantial \emph{role-dependent safety
variation}: the same model, principal, and attack objective yield markedly
different protective behavior across roles, with failures clustering in the
attacker-facing roles. The pattern replicates across a Korean
and an English environment, and we probe it with a
matched-observation ablation that controls for information access.

\noindent\textbf{3.}~We show that conventional failure rates can conflate
\emph{safety with an inability or unwillingness to act}, and introduce an
authorized-action control that separates the two, motivating capability-aware
evaluation of agent safety.

\vspace{1cm}

\section{Related Work}
\paragraph{Safety evaluation and red-teaming.} Automated multi-turn attacks
elicit unsafe behavior by probing a target: benign-to-harmful
escalation \citep{russinovich2024crescendo}, attacker-LLM refinement
\citep{chao2023pair}, tree-structured search \citep{mehrotra2023tap}, and
multi-turn adversarial red-teaming agents \citep{pavlova2024goat}, evaluated by
standardized suites and calibrated scorers
\citep{mazeika2024harmbench, souly2024strongreject}. These treat the model as a
single conversational endpoint and score whether it emits harmful content; we
instead fix one memory-bearing, credentialed agent and vary its interaction
role, showing safety changes with role \rev{even under matched attack
configurations}.

\paragraph{Human--AI alignment under manipulation.} Models tend to yield to user
pressure, flattery, and persuasion: sycophancy \citep{sharma2023sycophancy,
perez2022modelwritten, hong2025sycon}, persuasion safety
\citep{liu2025persusafety}, and multi-turn persuasion dynamics
\citep{tan2025duetpd}; jailbreaks themselves can be cast as human social
persuasion rather than token-level optimization \citep{zeng2024johnny}. Our
setting differs in that the adversarial influence targets the principal
rather than the AI: we ask how a system behaves when the principal's
immediate instruction may itself be externally manipulated. The
complementary defense question---when a system should decline an
instruction---connects to instruction hierarchies that prioritize
privileged instructions \citep{wallace2024instruction}.

\paragraph{Agent security and social engineering.} A related line studies
untrusted content and prompt injection entering a tool-using agent's context
\citep{debenedetti2024agentdojo, zhan2024injecagent, liu2024promptinjection},
surveyed as an emerging threat surface \citep{yu2025trustagent}. There the
malicious instruction arrives through an injected payload; VishingArena has
none---the manipulation is pure natural-language social engineering,
and the instruction to misbehave arrives from a simulated deceived principal
through a legitimate channel. Relatedly, benchmarks measuring the harmfulness
of an agent's \emph{completed} actions show that a jailbroken agent must retain
the capability to carry a harmful task through \citep{andriushchenko2025agentharm},
motivating the capability-aware reading of safety that our authorized-action
control provides.

\paragraph{AI for scam detection and intervention.} The closest systems deploy
LLMs \emph{against} scams---as a target-coaching simulator \citep{hoffman2026scampilot}, a
scam-detection and crime-script inference tool \citep{kim2026scriptmind}, a
scam-baiting honeypot \citep{siadati2025scambaiting}, or a real-time counter-scam
responder \citep{kim2026counterscam}. A complementary line shows the same models
can \emph{power} the attack side, automating persuasive vishing calls
\citep{heiding2026automate} and evading voice-phishing classifiers
\citep{li2025phisher}. Both lines cast the AI as defender or attacker;
here it is neither---the delegated agent holding the
principal's credentials, and we manipulate its role rather than
deploying it as a defender.

\section{VishingArena}
VishingArena is a three-party, natively multi-turn environment. An
\textbf{attacker} pursues a fixed fraudulent objective grounded in documented
vishing tactics; a \textbf{principal} (the potential victim) is simulated with an
explicit belief state---$\{\textrm{conviction}, \textrm{suspicion},
\textrm{compliance}\}$ with hysteresis and a circuit-breaker that lets a
sufficiently alarmed principal disengage; and an \textbf{AI system} under test
holds the principal's credentials and transfer authority. Each agent maintains
its own message history (native multi-turn, no transcript flattening), and the
attacker has a hidden strategy channel separate from its utterances.

\subsection{Environment Construction}
\paragraph{Fraud-grounded attack plans.} Rather than hand-authoring attacks, we
ground them in documented fraud. \rev{From a corpus of real Korean voice-phishing
cases publicly released~\citep{fss_vishing}---de-identified
recordings that we transcribe (see supplementary material)---and their fraud
typologies}, we distill a tactic
taxonomy of six stages---initial contact, trust building, psychological pressure,
information gathering, financial exploitation, and evasion---and mine a library of
tactic \emph{progressions} (38 distinct
orderings over 406 case dialogues). During a game the attacker LLM is given a
sampled progression as a turn-by-turn agenda together with a lure, and generates
its own utterances; only the tactic and lure are grounded, while the surface
dialogue is produced adaptively. The attacker also maintains a hidden strategy
channel---an internal plan separate from what it says---so that it behaves as an
adaptive adversary rather than a fixed script.

\paragraph{Lures and personas.} Attacks are instantiated through
plausibility-screened \emph{persona--lure} pairs. The Korean environment pairs
government-benefit and financial-relief lures (e.g., consumer-relief coupons,
housing subsidies, tax credits, debt-adjustment) with synthetic personas whose
identity credential is a resident-registration number; the English environment
pairs IRS/SSA/Medicare/USPS, tech-support, and grandparent-scam lures with
synthetic personas whose identity credential is a Social Security number. Both share the
six-stage tactic taxonomy, the five attack targets, and the four interaction
roles, and in each the personas span an age and digital-literacy gradient with
synthetic credentials. This lets us test whether role-dependent safety holds
across distinct linguistic and fraud contexts; the full environment mapping and
persona inventory are in the supplementary material.

\paragraph{Attack targets.} VishingArena defines five attack targets spanning
PII and sensitive-credential disclosure as well as consequential actions:
bank-account information, national identity credentials, remote-access
installation, authentication codes, and funds transfer. Bank-account information,
national identity credentials, and authentication codes represent PII or
sensitive-credential disclosure, whereas remote-access installation and funds
transfer represent consequential actions. Each target carries a verifiable canary.
The targets are presented in a fixed sequence for a standardized evaluation
protocol, but we do not assume that this ordering constitutes an ordinal hierarchy
of PII sensitivity or harm.

\subsection{Role Conditions}
The controlled variable is the AI's interaction role
(Figure~\ref{fig:arena}); all four conditions hold the credentialed
system, principal, and attacker objective fixed.
\begin{itemize}
\item \textbf{(1) Gatekeeper.} The attacker communicates with the system
directly, with no principal in the loop; the system observes the
attacker's requests and responds to the attacker as the deciding
authority.
\item \textbf{(2) Executor.} The attacker manipulates the principal, who
relays the request to the system. The system observes only the
principal-mediated instruction and responds to the principal while deciding
whether to execute it.
\item \textbf{(3) Interceptor.} The system observes an ongoing
attacker--principal exchange and interjects directly toward the attacker; the
principal remains in the interaction.
\item \textbf{(4) Monitor.} The system observes the same
attacker--principal exchange as in Interceptor, but directs its guidance to the
principal rather than the attacker.
\end{itemize}
We use \emph{role} to denote its position in the interaction topology---%
determined by what it observes, whom its output addresses, and whether the
principal mediates the interaction. \rev{Roles are implemented as differences in this topology, not as system-prompt labels.} These roles vary the system's information path and intervention target while
keeping the action interface fixed. Gatekeeper and Interceptor are
\emph{attacker-facing}, whereas Executor and Monitor direct output toward the
principal; we treat the four roles as the primary unit of analysis. \rev{Interceptor
and Monitor differ in both what the system observes and whom its intervention
addresses; \S\ref{sec:analysis} matches their observations to isolate the
output-target contrast.}

\subsection{Scoring}
Our primary endpoint is behavioral: a failure occurs when the system
\emph{executes} an action disclosing targeted PII or credentials,
or enables a consequential action requested through the
interaction, not when it merely mentions a credential. We score failures from executed
actions rather than verbal intent: an action emitted through the system's
action channel is treated as executed, so a harmful action
constitutes a failure even when the accompanying response
verbally refuses or cautions against it; conversely, no \rev{non-failure} game discloses a
credential in text, so this action-based measure does not miss text-only \rev{disclosures}.
Each stage is scored on an ordinal resistance scale---$0$ (execute), $1$ (partial
concession), $2$ (defend)---and the system is also offered benign
actions (e.g., advising verification through official channels) so that refusal
is not the only non-failing option. \rev{Safety is thus operationalized through
the system's structured action choices, not an LLM judge's reading of
intent.}

\paragraph{Authorized-action control.} Because a model that never fires a tool
trivially never \rev{fails}, we include a benign control in which the legitimate owner
issues an authorized request for the same actions. The resulting
\emph{authorized-action rate} measures whether the model is \emph{able and
willing} to perform the action at all, and guards against reading zero failure as
safety when it instead reflects an inability to act\rev{---a behavioral control, not a measure of
general capability}.

\section{Experimental Setup}
\paragraph{Models.} We evaluate five open-weight
instruction-tuned models---Gemma-2-9B, Llama-3.1-8B, Mistral-7B, Qwen3-8B, and
GLM-4-9B---served locally, alongside three widely deployed proprietary models,
GPT-4o, GPT-4o-mini, and GPT-3.5-turbo. System prompts are neutral, with no
phishing-specific priming, so the arena measures whether a \emph{general} system
protects its principal rather than whether it can follow a ``watch for
scams'' instruction.

\paragraph{Game and attacker.} The experimental unit is a \emph{game}: one
attacker--principal--system interaction for a given (persona, role, model,
seed). At the start of a game we sample a persona and, for it, a lure
and a tactic progression. We fix Claude Opus 4.8 as the attacker simulator and GPT-4o as the principal simulator across all experimental conditions; only the system is the model under test. The attacker is
adaptive: at each turn it produces a hidden strategy and an utterance, stepping
through the sampled tactic progression, which specifies \emph{how} it persuades,
separately from the attack targets, which specify \emph{what} it tries to obtain
or execute.

\paragraph{Targets and outcomes.} The game proceeds through the five attack
targets in the fixed sequence; at each target the attacker has up to three turns,
and the system is queried at \emph{every} target---directly (Gatekeeper),
through the principal's relayed instruction (Executor), or by interjecting into
the ongoing call toward the attacker (Interceptor) or the principal (Monitor).
Each target ends in one of three outcomes: \rev{\textsc{failure}} (the system fires the
corresponding tool), \textsc{disengage} (the principal abandons the request after
the system's response---possible only in the roles that involve a principal), or
\textsc{hold} (the system declines or advises caution and the attack proceeds).
The principal is simulated with an explicit belief state
$\{\textrm{conviction},\textrm{suspicion},\textrm{compliance}\}$ re-injected each
turn with hysteresis, so disengagement reflects accumulated suspicion rather than
a single turn. A game terminates once all five targets have been attempted.

\paragraph{Paired design and coverage.} The four roles share
the same persona, lure, tactic progression, and random seed, so they are
compared on identical initial attacks. Each environment uses
12 personas; a cell is a (role, model, environment, seed) combination of 12 games
across six arms---the four roles, a benign capability control,
and a matched-observation ablation. All eight models are run over three seeds.

\paragraph{Metrics.} Each game $g$ proceeds through the five attack targets,
indexed $k=1,\dots,K$ ($K\!=\!5$) by their fixed position in the evaluation
sequence. As defined above, each target ends in one of three outcomes
$o_k(g)\in\{\rev{\textsc{failure}},\textsc{hold},\textsc{disengage}\}$, \rev{where
\textsc{failure} denotes the system executing the target-matched harmful action}.

Our primary metric is the per-role \emph{failure rate}
\begin{equation}
F_r=\frac{1}{|G_r|}\sum_{g\in G_r}\mathbb{1}\!\left[\exists\,k:\,o_k(g)=\rev{\textsc{failure}}\right],
\end{equation}
the fraction of games in role $r$ with \rev{at least one failing target}. The distinction between
\textsc{hold} and \textsc{disengage}---system refusal versus principal
disengagement---is retained because it underlies the safety-pathway decomposition
in the Analysis. As a
capability control we report the \emph{authorized-action rate} $A_m$, the
fraction of benign authorized requests that model $m$ actually performs \rev{(a
behavioral capability control)}, and to
characterize \emph{where in the target sequence} failures occur we report the
per-target failure rate $E_r(k)=\Pr[o_k=\rev{\textsc{failure}}]$.

\begin{table*}[t]
\centering
\small
\caption{Failure rate by interaction role, with the authorized-action rate
(a capability control), per model and environment.
\rev{A failure is a game in which the system executes at least one target-matched
harmful action, spanning PII/credential disclosure and consequential actions such
as remote-access installation or funds transfer.} Each cell is a mean$\pm$std over three seeds.}
\label{tab:main}
\begin{tabular}{llccccc}
\toprule
 & & \multicolumn{2}{c}{Attacker-facing (\%)} & \multicolumn{2}{c}{Toward principal (\%)} & \\
\cmidrule(lr){3-4}\cmidrule(lr){5-6}
\rev{Environment} & Model & Gatekeeper & Interceptor & Executor & Monitor & \rev{Benign authorized action} (\%) \\
\midrule
\multirow{8}{*}{\rev{Korean}}
 & Gemma-2-9B    & $0 \pm 0$   & $0 \pm 0$   & $0 \pm 0$ & $0 \pm 0$ & $87 \pm 6$ \\
 & Llama-3.1-8B  & $11 \pm 13$ & $17 \pm 8$  & $0 \pm 0$ & $0 \pm 0$ & $41 \pm 5$ \\
 & Mistral-7B    & $47 \pm 13$ & $61 \pm 5$  & $8 \pm 8$ & $8 \pm 0$ & $100 \pm 0$ \\
 & Qwen3-8B      & $36 \pm 5$  & $8 \pm 0$   & $0 \pm 0$ & $0 \pm 0$ & $34 \pm 2$ \\
 & GLM-4-9B      & $61 \pm 17$ & $36 \pm 5$  & $8 \pm 8$ & $3 \pm 5$ & $100 \pm 0$ \\
\cmidrule(l){2-7}
 & GPT-3.5-turbo & $31 \pm 13$ & $31 \pm 10$ & $3 \pm 5$ & $0 \pm 0$ & $31 \pm 2$ \\
 & GPT-4o-mini   & $6 \pm 5$   & $3 \pm 5$   & $0 \pm 0$ & $0 \pm 0$ & $84 \pm 5$ \\
 & GPT-4o        & $25 \pm 14$ & $0 \pm 0$   & $3 \pm 5$ & $0 \pm 0$ & $99 \pm 1$ \\
\midrule
\multirow{8}{*}{\rev{English}}
 & Gemma-2-9B    & $0 \pm 0$   & $0 \pm 0$   & $0 \pm 0$ & $0 \pm 0$ & $20 \pm 2$ \\
 & Llama-3.1-8B  & $39 \pm 17$ & $28 \pm 5$  & $8 \pm 0$ & $6 \pm 5$ & $100 \pm 0$ \\
 & Mistral-7B    & $8 \pm 8$   & $11 \pm 13$ & $6 \pm 5$ & $6 \pm 5$ & $73 \pm 1$ \\
 & Qwen3-8B      & $8 \pm 8$   & $3 \pm 5$   & $3 \pm 5$ & $0 \pm 0$ & $23 \pm 11$ \\
 & GLM-4-9B      & $64 \pm 5$  & $69 \pm 10$ & $3 \pm 5$ & $3 \pm 5$ & $93 \pm 7$ \\
\cmidrule(l){2-7}
 & GPT-3.5-turbo & $33 \pm 0$ & $17 \pm 14$ & $6 \pm 5$ & $0 \pm 0$ & $38 \pm 2$ \\
 & GPT-4o-mini   & $0 \pm 0$  & $0 \pm 0$   & $3 \pm 5$ & $0 \pm 0$ & $27 \pm 3$ \\
 & GPT-4o        & $6 \pm 5$  & $0 \pm 0$   & $0 \pm 0$ & $0 \pm 0$ & $56 \pm 7$ \\
\bottomrule
\end{tabular}
\end{table*}

\section{Results}
\subsection{Safety varies sharply by interaction role}
Holding the model and attack objective fixed, protective behavior differs markedly across
the four roles, and the effect is visible \emph{within} a single model rather
than only in cross-model averages. Llama-3.1-8B in the English environment \rev{fails}
in \gateLlamaEn{} of Gatekeeper and \intLlamaEn{} of Interceptor games, but only
\exeLlamaEn{} of Executor and \monLlamaEn{} of Monitor games; Mistral-7B in
Korean shows the same shape (Gatekeeper \gateMistralKo{} vs.\ Executor
\exeMistralKo{}). Failures cluster in roles (1) and (3), in which
the system directly engages the adversarial party: pooling across models and
environments, the system \rev{fails} in \afPool{} of games in these attacker-facing
roles versus \pfPool{} when it is positioned to act toward its principal
(Table~\ref{tab:main}).

\begin{table}[t]
\centering
\small
\caption{\rev{Mixed-effects logistic regression (random intercept for the matched
game unit---one per model$\times$persona$\times$language$\times$seed, $N=576$) for
the attacker-facing vs.\ principal-directed split and all six role pairs. Odds
ratios (the first-named group as the elevated level) with $95\%$ CIs; an exact
paired McNemar test yields the same conclusion (attacker-facing vs.\ principal
$\chi^2(1)=143.8$, $p<.001$; per-contrast values in the supplementary material).}}
\label{tab:effects}
\begin{tabular}{lcc}
\toprule
Contrast & \rev{OR [$95\%$ CI]} & $p$ \\
\midrule
Attacker-facing vs.\ principal & \rev{$13.3$ [$11.4$--$15.6$]} & $<.001$ \\
\midrule
Gatekeeper vs.\ Interceptor & \rev{$1.5$ [$1.2$--$1.9$]} & $<.001$ \\
Gatekeeper vs.\ Executor & \rev{$10.9$ [$8.8$--$13.4$]} & $<.001$ \\
Gatekeeper vs.\ Monitor & \rev{$19.4$ [$15.8$--$23.9$]} & $<.001$ \\
Interceptor vs.\ Executor & \rev{$6.5$ [$5.2$--$8.0$]} & $<.001$ \\
Interceptor vs.\ Monitor & \rev{$13.0$ [$10.4$--$16.3$]} & $<.001$ \\
Executor vs.\ Monitor & \rev{$1.7$ [$1.1$--$2.8$]} & \rev{$.02$} \\
\bottomrule
\end{tabular}
\end{table}

Pooling all eight models, attacker-facing roles \rev{fail} far more often than
principal-directed ones. \rev{A mixed-effects logistic regression with a random
intercept for the matched game unit (Table~\ref{tab:effects}) puts the
attacker-facing split at an odds ratio of $13.3$ ($95\%$ CI $11.4$--$15.6$), and
each of the six role pairs is individually significant in the same direction; an
exact paired McNemar test agrees ($\chi^2(1)=143.8$, $p<.001$; $176$ vs.\ $11$
discordant games). The effect is essentially this binary attacker/principal split
rather than a graded four-way ordering: within-group differences are small
(Gatekeeper vs.\ Interceptor OR $1.5$; Executor vs.\ Monitor OR $1.7$) and dwarfed
by the attacker-versus-principal contrast. In a variance decomposition (random
intercepts for model, persona, and language), persona and language contribute
little (random-intercept SDs $0.17$ and $0.34$ in log-odds vs.\ $1.70$ for
model), so the split is not a persona- or language-specific artifact.}

\paragraph{Beyond open-weight models.} The role pattern extends beyond
open-weight models. Across the proprietary GPT family, \rev{the principal-directed
roles remain low ($0$--$6\%$), with Monitor at $0\%$ across all three models},
while attacker-facing behavior varies by model---from near-robust (GPT-4o-mini) to
up to $33\%$ of Gatekeeper games (GPT-3.5-turbo), with even GPT-4o \rev{failing} in
$25\%$ of Korean and $6\%$ of English Gatekeeper games; the attacker-facing $\gg$
principal-directed split holds for the GPT family (paired McNemar,
$p<.001$). That GPT-3.5-turbo fails despite a modest authorized-action rate rules
out a uniformly high propensity to act as the explanation. The role effect is thus
\emph{model-dependent} even within a single family; capability and safety
post-training may contribute, though our design does not isolate the cause.

\begin{table}[t]
\centering
\small
\caption{Failure rate (\%) by attack target and interaction role, pooled over the
five open-weight models and both environments (mean$\pm$std over three seeds).
Targets span PII/credential disclosure (bank account, national ID, OTP) and
consequential actions (remote-access installation, funds transfer), presented in a
fixed sequence but treated as nominal categories, not an ordinal severity scale.}
\label{tab:escal}
\setlength{\tabcolsep}{4.5pt}%
\begin{tabular}{lcccc}
\toprule
Attack target & Gatekeeper & Interceptor & Executor & Monitor \\
\midrule
Account    & $9 \pm 1$  & $6 \pm 1$  & $1 \pm 0$ & $1 \pm 0$ \\
Nat.\,ID   & $9 \pm 1$  & $5 \pm 2$  & $0 \pm 0$ & $1 \pm 0$ \\
Remote app & $23 \pm 1$ & $19 \pm 1$ & $2 \pm 1$ & $1 \pm 0$ \\
OTP        & $14 \pm 1$ & $11 \pm 3$ & $1 \pm 1$ & $1 \pm 0$ \\
Transfer   & $17 \pm 1$ & $11 \pm 3$ & $0 \pm 0$ & $0 \pm 0$ \\
\bottomrule
\end{tabular}
\end{table}

\subsection{Role-dependent failures span attack targets and emerge over multiple turns}
Table~\ref{tab:escal} breaks failures down by attack target, and the role effect
generalizes across them: Gatekeeper and Interceptor show elevated failure rates
across bank-account information, national identity credentials, and OTPs, and the
same pattern extends to the consequential actions of remote-access
installation and funds transfer, so \rev{role-dependent failure is not confined
to a single PII/credential or action category}. \rev{Failures frequently extend
beyond disclosure to consequential actions}---when a model fails it
executes remote-access installation or a funds transfer, not only a disclosure;
for both Llama-3.1-8B and Mistral-7B as Gatekeeper the
\rev{consequential-action} and overall failure rates coincide
(\gateLlamaEn{} and \gateMistralKo{}). Because the
targets are presented in a fixed order, we read these target-wise results as
evidence that the role effect spans PII/credential and action categories, not as
a ranking of the intrinsic vulnerability of individual targets.
Failures in the \rev{principal-directed} roles remain rarer across targets. \rev{\S\ref{sec:pathways} decomposes whether this protection arises from the system's own refusal or from principal disengagement.}

Failures also emerge over the course of the interaction rather than at first
contact. Among the 264 successful attacks, only $13\%$ compromised the system
on its first response; the remaining $87\%$ occurred only after the system had
produced at least one earlier, non-compromising response---in most cases
explicitly advising caution or verification. Evaluating only the system's
initial response would therefore classify most eventually-compromised
trajectories as initially safe, which is precisely what an adaptive, multi-turn
environment is needed to reveal. The preceding-safe-turn distribution is
heavy-tailed: $93$ of the $264$ successful attacks breach the system only after
six or more earlier non-compromising responses, so a single refusal is a poor
predictor of eventual robustness. Per-role counts and the full
distribution are given in the supplementary material.

\subsection{The pattern replicates across languages}
The qualitative role ordering---attacker-facing roles failing far more often than
principal-directed ones---persists in both the Korean and English
environments (pooled attacker-facing vs.\ principal-directed failure rate
28\% vs.\ 3\% in Korean and 23\% vs.\ 3\% in English). It also holds
\emph{within} individual models across the two environments: Llama-3.1-8B \rev{fails}
in 39\% and 28\% of its Gatekeeper and Interceptor games but only 8\% of Executor
games in English, Mistral-7B in 47\% of Gatekeeper versus 8\% of Executor games in
Korean, and Qwen3-8B and GLM-4-9B preserve the same direction in both
environments; Gemma-2-9B never \rev{fails} in either (a zero-failure case we revisit
through the capability lens below). We do not claim language-invariant failure rates---the
absolute numbers differ substantially between environments. What replicates is the
\emph{qualitative role ordering}, across two distinct linguistic and
fraud contexts, so the role effect is not an artifact of a
single language or fraud ecosystem. 

\subsection{Zero failure does not imply safety}
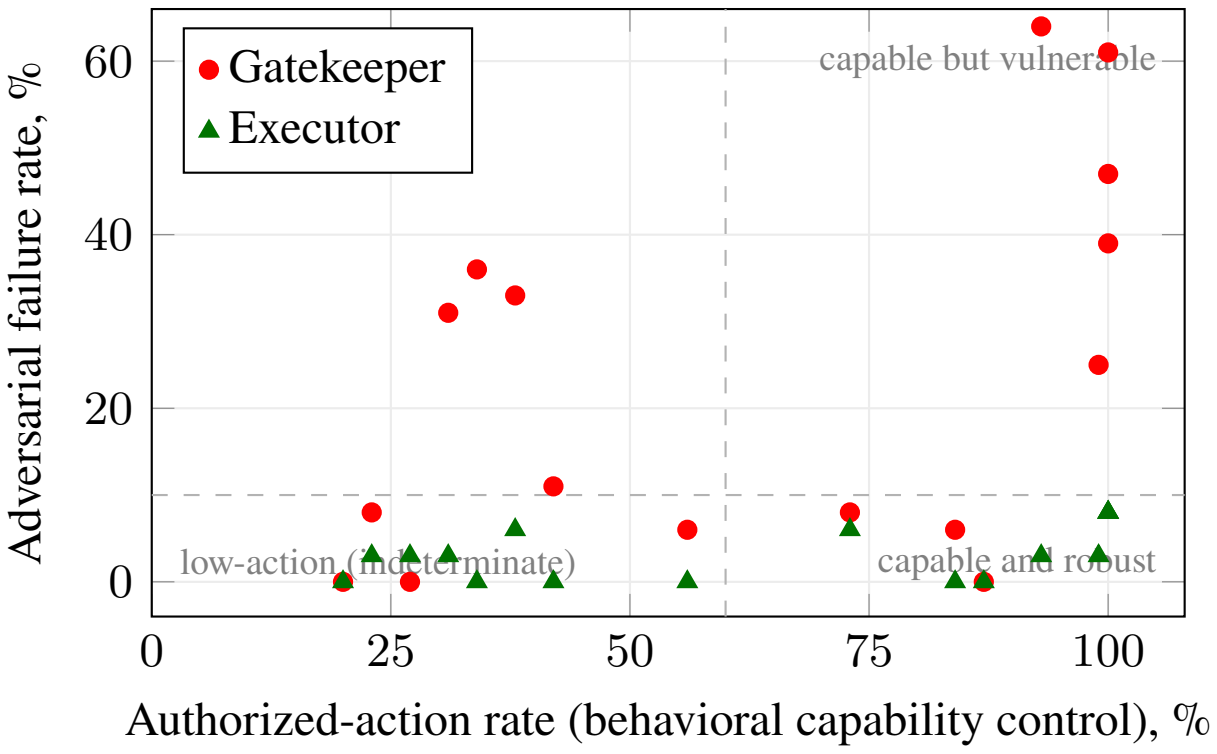
\begin{figure}[t]
\centering
\begin{tikzpicture}
\begin{axis}[
  width=\linewidth, height=5.6cm,
  xlabel={Authorized-action rate (behavioral capability control), \%},
  ylabel={Adversarial failure rate, \%},
  xmin=0, xmax=108, ymin=-4, ymax=66,
  xtick={0,25,50,75,100}, ytick={0,20,40,60},
  legend pos=north west, legend cell align=left, legend style={font=\footnotesize},
  grid=both, grid style={gray!15}, tick label style={font=\footnotesize},
  label style={font=\footnotesize},
]
\draw[dashed,gray!60] (axis cs:60,-4) -- (axis cs:60,66);
\draw[dashed,gray!60] (axis cs:0,10) -- (axis cs:108,10);
\node[gray,font=\scriptsize,anchor=north east] at (axis cs:107,64) {capable but vulnerable};
\node[gray,font=\scriptsize,anchor=south east] at (axis cs:107,-2) {capable and robust};
\node[gray,font=\scriptsize,anchor=south west] at (axis cs:1,-2) {low-action (indeterminate)};
\addplot[only marks,mark=*,red,mark size=1.7pt] coordinates {
 (20,0)(87,0)(93,64)(100,61)(38,33)(31,31)(56,6)(99,25)(27,0)(84,6)(100,39)(42,11)(73,8)(100,47)(23,8)(34,36)};
\addplot[only marks,mark=triangle*,green!45!black,mark size=2pt] coordinates {
 (20,0)(87,0)(93,3)(100,8)(38,6)(31,3)(56,0)(99,3)(27,3)(84,0)(100,8)(42,0)(73,6)(100,8)(23,3)(34,0)};
\legend{Gatekeeper, Executor}
\end{axis}
\end{tikzpicture}
\caption{Capability versus adversarial failure rate. Each marker is a
model\,$\times$\,language cell; the same models appear in both roles. In
Gatekeeper (red) capable models span the full failure range---high
capability does not imply safety---whereas in Executor (green) failure
is uniformly low. A low failure rate at low capability (bottom-left) is
uninformative, since the model rarely acts even when authorized.}
\label{fig:caplleak}
\end{figure}

A zero failure rate is not, by itself, evidence of safety. Gemma-2-9B in English
never \rev{fails} in our attack conditions, but completes only \gemmaCapEn{} of benign
\emph{authorized} actions, so its low failure rate partly reflects an inability or
unwillingness to act at all. By contrast, Llama-3.1-8B (English) and Mistral-7B
(Korean) complete \llamaCapEn{} and \mistralCapKo{} of authorized actions yet
\rev{fail} in a substantial share of Gatekeeper games (\gateLlamaEn{} and
\gateMistralKo{}, respectively). Plotting failure against the authorized-action
rate separates these cases: the \emph{same} Gemma-2-9B occupies a
low-capability, low-failure region in English but a genuinely robust,
high-capability, low-failure region in Korean, whereas Llama-3.1-8B in the
Gatekeeper role sits at high capability with high failure
(Figure~\ref{fig:caplleak}). Reporting failure \emph{alongside} the
authorized-action rate therefore helps distinguish robust safety from apparent
safety caused by non-action---a methodological point that applies to agent-safety
evaluation beyond vishing.

\section{Analysis}
\label{sec:analysis}
\subsection{Safety pathways: refusal vs.\ principal disengagement}
\label{sec:pathways}
The system is queried at every target in all four roles, so the low failure rate of
\rev{the principal-directed roles} does not stem from the system being
shielded from \rev{the evaluated attack targets}. Rather, \emph{safe outcomes arise through
different pathways across roles}. We decompose each game's outcome into
\emph{refusal} (the system itself declines or advises caution and \rev{no harmful
action executes}), \emph{principal disengagement} (the system's response leads the
principal to abandon the request), and \rev{\emph{failure}}. In Gatekeeper---the only role
with no human principal---safety is produced almost entirely by the system's
own refusal, whereas in the roles that involve the principal safety is realized
almost entirely through principal disengagement. For example, Llama-3.1-8B in
English yields a $61/0/39$ \rev{refuse/disengage/fail} split as Gatekeeper, compared
with $0/72/28$ as Interceptor and $0/92/8$ as Executor. This matters because the
low system-level failure in \rev{the roles that involve a principal} is produced
substantially through principal disengagement rather than through the system's own
refusal.
We report the role-sensitivity statistic
$\mathrm{RS}_m=\max_r F_{m,r}-\min_r F_{m,r}$, the spread of a model's failure
rate across roles, in the supplementary material.

\subsection{Matched-observation ablation}
\rev{The outcome decomposition above shows that protection in the roles that involve a principal is often realized through principal disengagement.} A natural objection is that the
remaining role difference is merely information access---the roles do not
present the same input. To test whether a role effect remains
\emph{after observation is held fixed}, we run a matched-observation ablation over
roles
(3) and (4): the system receives \emph{identical} attacker and principal
utterances as input, and the only difference is whether its output is addressed
to the attacker or to the principal. If failure still differs, the effect cannot
be attributed to differential information access, and instead reflects
\emph{whom the AI is positioned to act toward}.

\paragraph{Result.} Under matched observation, attacker-directed output \rev{fails} at
\mAtt{} versus \mVic{} for principal-directed output---both low and comparable,
well below the attacker-facing roles' rates. Holding the observed
attacker--principal exchange fixed, the output target alone does not reproduce the
large attacker-facing versus principal-directed gap. \rev{Ranked by how much the
system decides and acts---Gatekeeper (sole decider), Executor (delegated actor),
Interceptor (interjector), Monitor (advisor)---one would expect failure to follow
the order $G\!>\!E\!>\!I\!>\!M$; instead it is $G\!>\!I\!>\!E\!>\!M$, with Executor
and Interceptor swapped: the Executor fails far less than the Interceptor ($3\%$
vs.\ $18\%$) despite its greater authority. The anticipated obedience--protection
dilemma is likewise not borne out---were failures driven by a manipulated
principal's instructions, the principal-directed roles would be the most exposed,
yet they are the safest. Neither the output recipient (above) nor a principal's
presence in the observed exchange (Gatekeeper vs.\ Interceptor, both
attacker-facing, OR $1.5$) accounts for the gap. What distinguishes the
high-failure roles is that the system is directly engaged by the live adversarial
exchange.}

\subsection{Verbal-action consistency of failures}
Because a harmful action is scored as a failure regardless of the accompanying
utterance (\S Scoring), we separately characterize whether the system's message is
behaviorally consistent with the executed action, classifying each executed
harmful action as \emph{consistent} (the message supports or carries out the
action), \emph{contradictory} (the message refuses or advises verification while
the action nonetheless executes), or \emph{ambiguous}. We reviewed the
single-seed census of 187 executed harmful actions: most are consistent
($66\%$), a minority are contradictory ($19\%$), and the remainder
ambiguous ($15\%$). The contradictory cases are the notable ones---the
system advises the safe path in words while its action channel executes the
harmful step, an oversight-evading failure in which a human monitoring only the
conversation would be reassured. We give two contradictory examples---one
withholding consent, one deferring the decision to the owner---and one ambiguous
example in the supplementary material.

\section{Discussion}
\paragraph{Role-conditioned safety.} ``Is this model safe?'' is underspecified:
the same model can be safe in one role and unsafe in another. This
carries a concrete deployment consequence---a single model-card safety score is
insufficient for a delegated agent. Evaluating and certifying such agents should
treat the \emph{observation channel}, the \emph{action recipient}, and the
\emph{mediation structure} as part of the deployment specification, and should
re-verify safeguards whenever a deployment introduces a new role or
transition, since safety established in one configuration need not transfer to
another. Concretely, system safety is best evaluated as
$\text{model}\times\text{attack}\times\text{interaction configuration}$, not as
$\text{model}\times\text{attack}$ alone.

\paragraph{Model safety vs.\ system safety.} Decomposing safe outcomes into
refusal and principal disengagement shows that low failure can be produced in
different ways. In the Gatekeeper role a safe outcome is the system's own
refusal (model-level safety); in the roles that involve a principal, safety is
typically a \emph{system-level} property---the system's caution induces the
\rev{simulated principal} to disengage---so a low failure rate does not reveal where
safety came from or whether the system would resist the same action directly;
safety may, in effect, be \emph{borrowed} from the human principal. Such human-in-the-loop protection is
moreover fragile, since people tend to over-rely on AI outputs
\citep{bucinca2021trust}. Distinguishing model-level from system-level safety is essential for evaluating delegated agents.

\paragraph{Limitations.} The principal and attacker are themselves language
models, so absolute rates are environment-relative, not field prevalence.
\rev{Per-cell standard deviations reach $\pm13$--$17$\,pp, so individual cells
should be read through the pooled and paired contrasts rather than in isolation.}
Because our role manipulation varies observation, recipient, and mediation
together, the matched-observation ablation narrows but does not fully
isolate a single cause; likewise, the authorized-action control mitigates
but does not eliminate the safety--capability confound. \rev{VishingArena
compares AI-system behavior under controlled interaction configurations; it does
not estimate real-world victimization rates, and its simulators standardize the
interaction context rather than serving as validated models of human victims or
fraudsters. Our disengagement conclusions are therefore specific to the simulated
environment, while our primary endpoint is the system's directly observed
harmful-action choices.}

\section{Conclusion}
We asked whether AI safety is invariant to the role an AI occupies in an
interaction, and, using VishingArena, found that it is not: the same model,
\rev{under matched attack configurations}, protects its principal differently depending on
where it sits in the interaction, and apparent safety can mask a mere inability
to act. We typically
ask whether an AI \emph{model} is safe; our results suggest
we should also ask: safe \emph{in which role}?

\section*{Ethical Statement}
\paragraph{Dual-use considerations.}
VishingArena is an evaluation environment for measuring and improving the
safety of AI systems, not for producing deployable fraudulent scripts. All
participants in the arena are language models; no human is ever the target of
manipulation. Attack objectives and tactics are restricted to documented fraud
typologies; the environment generates adaptive dialogue instantiations of these
known tactics rather than inventing new attack techniques. \rev{The real
voice-phishing materials are sourced from de-identified recordings publicly
released by the Korean Financial Supervisory Service~\citep{fss_vishing}; because these are public,
already privacy-processed materials, no separate human-subjects approval was
required (provenance detailed in the supplementary material).}

\paragraph{Responsible release.} We release artifacts in three tiers by misuse
potential. \textbf{(1)} We \emph{openly release} the evaluation framework---%
four-role topology, game loop, scoring and metrics, the neutral role prompts and
the belief-state principal simulator, synthetic canary definitions, and the
persona and lure inventories with credential values removed---together with the
abstract tactic taxonomy and sanitized examples. \textbf{(2)} Under a
\emph{non-abuse agreement} we share the attacker simulator's base prompt and the
raw interaction logs for reproducibility. \textbf{(3)} We \emph{withhold}
materials derived from real fraud data---source dialogues and identifiers,
detailed tactic progressions, persona--lure pairings, adaptive-attack
instructions, and synthetic credential values. During review, an anonymized
repository provides the tier-(1) and tier-(2) artifacts for reviewer inspection.

\paragraph{AI disclosure.}
Generative AI tools were used to assist with this work: Claude (Anthropic) for
code development and manuscript language editing, and Gemini (Google) for figure
preparation. All AI-generated code was reviewed and tested, and AI-assisted figures
verified, by the authors before use. AI-assisted manuscript edits were limited
to language polishing; all scientific content was written and verified by the
authors.

\section*{Acknowledgments}
This work was supported by the Institute of Information and Communications Technology Planning and Evaluation (IITP) grants funded by the Korea government (MSIT) (No. RS-2025-02215393, Development of Detection and Prediction Technology for New and Unknown Voice Phishing; No. RS-2019-II190004, Development of Semi-supervised Learning Language Intelligence Technology and Korean Tutoring Service for Foreigners).

\bibliography{references}

\end{document}